# xSleep-RAG: Retrieval-Augmented Generation for Explainable Sleep Foundation Models

Young-Seok Kweon
*Dept. of Artificial Intelligence*
*Korea University*
Seoul, Republic of Korea
youngseokkweon@korea.ac.kr

Gi-Hwan Shin
*Dept. of Artificial Intelligence*
*Korea University*
Seoul, Republic of Korea
gh_shin@korea.ac.kr

***Abstract*—Sleep is essential to human health. Recent sleep foundation models use overnight polysomnography (PSG) to predict a range of diseases and have shown strong predictive performance. Even with strong performance across a cohort, individual risk scores can be difficult to interpret and trust without clinical context and supporting evidence. To provide this context, we propose xSleep-RAG, a retrieval-augmented generation framework that connects disease scores from a pretrained sleep foundation model with relevant clinical literature. The model uses a PSG recording and the subject's age and sex to produce a separate score for each disease. When a user asks about the six-year risk of a particular disease, xSleep-RAG extracts the disease name and uses embedding-based retrieval and reranking to identify the corresponding model output. It then selects the corresponding score, searches PubMed for studies on sleep and the requested disease, and ranks the retrieved articles by relevance. A language model uses the selected score and retrieved abstracts to produce a qualitative risk statement and a separate clinical explanation with citations. On the Sleep Heart Health Study dataset, disease extraction achieved 98.92% accuracy and medical entity linking achieved 100% accuracy among correctly extracted queries. Using the five highest-ranked articles, xSleep-RAG achieved 79.40% citation recall, 60.92% citation precision, and 68.94% citation F1. xSleep-RAG thus adds clinical context to sleep-based disease predictions through explanations that cite the supporting literature.**

## I. Introduction

Sleep is essential to human health, supporting cognitive function, emotional regulation, and cardiovascular and metabolic health [1], [2]. Insufficient sleep and untreated sleep disorders are associated with adverse health outcomes, making sleep assessment relevant beyond the diagnosis of sleep disorders alone [3]. Polysomnography (PSG) records brain activity, breathing, cardiac activity, and other physiological signals throughout the night [4]. These complementary measurements allow researchers to investigate the relationship between sleep and future health outcomes [5].

Machine learning is being applied to a range of problems in neuroscience and sleep medicine [6]–[14]. More recently, sleep foundation models have aimed to learn reusable representations from large collections of sleep recordings, reducing dependence on task-specific labels and enabling multiple downstream applications. PFTSleep learns representations from full-night, multichannel PSG and applies them to sleep-stage classification [11]. SleepFM extends multimodal representation learning to sleep analysis and prediction of subsequent disease outcomes [13]. SleepLM further connects PSG with natural language, supporting tasks such as sleep captioning and cross-modal retrieval [15].

Despite these advances, interpreting and communicating disease predictions from sleep foundation models remains challenging. SleepFM provides analyses of different sleep stages and physiological modalities, but these analyses do not directly connect individual disease predictions to relevant clinical evidence [13]. In particular, a disease-risk score alone does not explain its clinical significance or provide supporting medical references. Recent work also highlights the difficulty of distinguishing meaningful physiological representations from artifacts and demographic or dataset-specific confounds [16]. Although natural-language explanations can make predictions easier to understand, their reliability depends on whether the information presented is supported by appropriate evidence. Disease predictions therefore need to be communicated with relevant clinical context and supporting evidence.

Medical retrieval-augmented generation (RAG) offers a way to connect generated explanations to external clinical knowledge [17]. Almanac retrieves medical information to support responses to clinical questions, while MedRAG systematically examines how biomedical corpora, retrieval methods, and language models affect medical question answering [18], [19]. Retrieval can address a limitation of sleep foundation models by providing clinical evidence that is absent from their disease prediction scores. By retrieving relevant medical literature, RAG can connect these predictions to published findings and provide references for the generated explanations. Such literature-based context does not, by itself, reveal which physiological features caused an individual model prediction.

In this work, we propose xSleep-RAG, a retrieval-augmented framework for explaining disease predictions from a sleep foundation model using clinical literature. Given a natural-language question, xSleep-RAG identifies the target disease and locates its corresponding output in SleepFM's frozen prediction head using embedding-based retrieval and reranking. The framework then searches PubMed, an external literature source, for relevant clinical studies and ranks the retrieved articles to support explanation generation. Based on the selected prediction and retrieved evidence, it generates a response that distinguishes the model's output from the clinical context provided by the literature, with references to the supporting publications. xSleep-RAG provides a literature-grounded explanation of sleep-based disease predictions while preserving the original model output and leaving the underlying prediction model unchanged.

## II. Related Work

### *A. Sleep Foundation Models and Explainability*

PFTSleep pretrains a transformer by reconstructing masked or augmented signal patches across a full-night recording, then trains a sleep-stage classifier on the learned representations [11]. SleepFM instead uses a leave-one-out contrastive objective: each modality embedding is aligned with an aggregate of the remaining modalities [13]. Its downstream evaluations include time-to-event disease prediction, extending beyond sleep-stage classification. SleepFM also investigates how different sleep stages and physiological modalities contribute to disease prediction [13]. However, these analyses do not directly connect individual disease predictions to relevant clinical literature. xSleep-RAG uses the released SleepFM encoder and prediction head without modifying them, focusing instead on identifying the requested disease output and explaining it using supporting clinical evidence.

SleepLM learns a joint PSG–text representation using contrastive alignment, caption generation, and signal reconstruction [15]. Its sleep-captioning and cross-modal retrieval evaluations test whether physiological recordings and textual descriptions can be associated. In contrast, xSleep-RAG does not learn a new PSG–text representation. Instead, it maps natural-language disease queries to the corresponding outputs of an existing disease predictor and connects the selected predictions to relevant clinical literature. This allows xSleep-RAG to provide literature-grounded explanations without training a new signal–language model.

### *B. Retrieval-Augmented Generation in Medicine*

Almanac combines retrieval with clinical question answering and uses physician assessment to evaluate response factuality, completeness, and safety [18]. MedRAG introduces the MIRAGE benchmark, comprising 7,663 questions from five medical QA datasets, and compares 41 combinations of corpora, retrievers, and language models [19]. It reports sensitivity to retrieved-context size and evidence placement, making retrieval configuration an explicit experimental variable rather than a fixed preprocessing step. The retrieval targets in these studies are textual sources used to answer medical questions. In xSleep-RAG, retrieval has two outputs: an index identifying the requested disease in a frozen prediction head and publications relevant to that disease.

## III. Proposed Method

Figure 1 shows how xSleep-RAG uses pretrained SleepFM for disease prediction, selects the output that corresponds to the user's question, and retrieves relevant clinical literature to generate an explanation with citations.

### *A. Inputs and Query Construction*

For recording $i$, $X_i$ denotes the overnight PSG, $a_i$ the age in years, and $s_i$ the sex recorded at the PSG visit. For the disease prediction head, we use $\widetilde{a}_i = a_i/100$ and encode $\widetilde{s}_i$ as 0 for male and 1 for female. The user query gives age in years and expresses sex in words.

For each of the four diseases, we use the following question template.

> What does this {age}-year-old {man/woman}'s overnight sleep recording tell us about {his/her} risk of developing {disease name}?

For all-cause mortality, the question ends with “risk of death from any cause?”

### *B. Disease Prediction and Sleep Staging*

We follow the released SleepFM pipeline for channel organization and signal scaling [13]. We also follow its resampling and filtering procedures, which are commonly used in EEG research [20]–[22].

The disease prediction pathway uses a frozen encoder $E_\theta$ and a frozen demographic-aware prediction head $H_\phi$.

$$Z_i = E_\theta(X_i), \tag{1}$$

$$\mathbf{r}_i = H_\phi(Z_i, \widetilde{a}_i, \widetilde{s}_i) \in \mathbb{R}^{1065}, \tag{2}$$

where $Z_i$ contains the modality embeddings and $\mathbf{r}_i$ contains the prediction scores. Let $d$ denote the outcome specified in the query and $j_d$ its corresponding output index. The selected score is

$$r_{i,d} = \mathbf{r}_i[j_d].$$

Under the Cox proportional-hazards formulation used to train the head [13], the score $r_{i,d}$ for outcome $d$ is a log-relative-hazard score.

$$h_d(t \mid X_i, a_i, s_i) = h_{0,d}(t) \exp(r_{i,d}). \tag{3}$$

For the outcome specified in the query, we compute two percentiles of the selected score. The first compares the score with those of other SHHS1 study participants in the same age band (26–64 or 65 years and older) and sex. The second compares it with those of all other participants in the study cohort. Each comparison uses scores from the same prediction output, excludes the target participant, and assigns tied scores their midrank. The answer generator receives the raw score and both percentiles.

The pretrained SleepFM sleep staging head uses the modality embeddings to predict wake, N1, N2, N3, or REM in 5-s intervals. We assign each 30-s epoch its most frequent predicted stage and break ties by choosing the tied stage predicted closest to the epoch center. From the predicted sleep stages, we estimate total sleep time, the duration and proportion of each sleep stage, sleep onset latency, wake after sleep onset, and sleep efficiency. Sleep onset latency is estimated using the SHHS lights-off marker. Sleep efficiency is the proportion of analyzed epochs within the SHHS time-in-bed window classified as sleep.

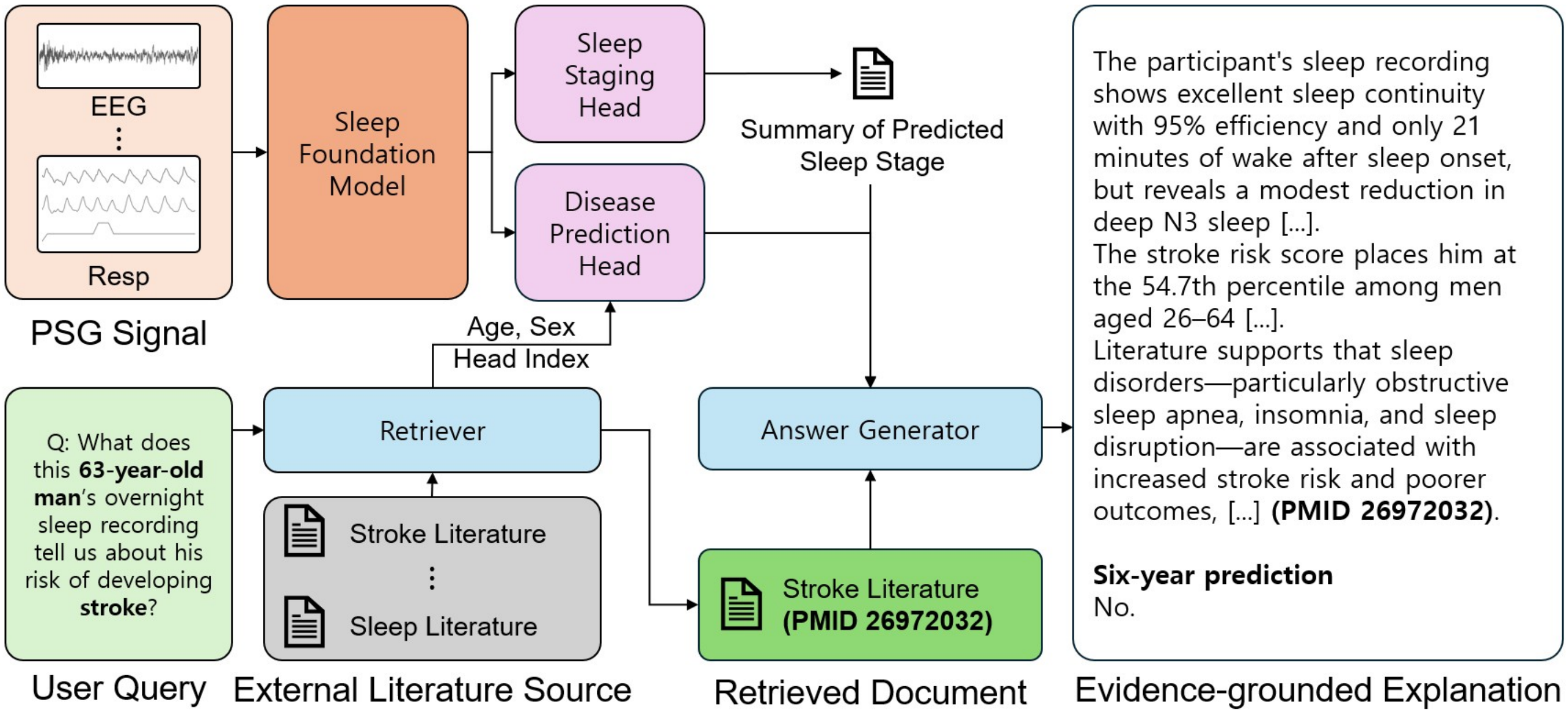

Fig. 1. Overview of xSleep-RAG. We use SleepFM [13] as the sleep foundation model and Qwen3.8-9B-Distill as the answer generator.

We use Qwen3.8-9B-Distill (Empero, `empero-ai/Qwen3.8-9B-Distill`) to summarize each participant's predicted sleep measures using the National Sleep Foundation (NSF) recommendations on sleep duration and quality [23], [24].

## *C. xSleep-RAG Retriever*

The xSleep-RAG retriever converts a user query into a head index and top-$k$ articles, as shown in Fig. 2. The retriever consists of an Info Extractor, a Head Retriever, and a Relevance Score Evaluator. It uses a Search Engine to query PubMed.

The Info Extractor uses Qwen3.8-9B-Distill to extract the disease expression, age, sex, possessive pronoun, and any explicitly stated prediction horizon from the user query. These fields form a structured record, represented as `info.json` in Fig. 2. The disease expression guides medical entity linking, literature search, and article relevance scoring.

The Head Retriever performs medical entity linking by matching the extracted disease expression to an entry in the SleepFM output definitions and returning its output index. The head definition is a Markdown document containing the output indices, original identifiers, and phenotype labels from the output definitions released with SleepFM [13]. Qwen3-Embedding-0.6B retrieves 20 candidate entries, and Qwen3-Reranker-4B selects the top-ranked entry [26]. Its output index is returned as the head index $j_d$, which identifies the prediction score $r_{i,d}$ for the requested outcome $d$. The head definition describes the available disease outputs; question-specific answer mappings are kept separately for evaluation.

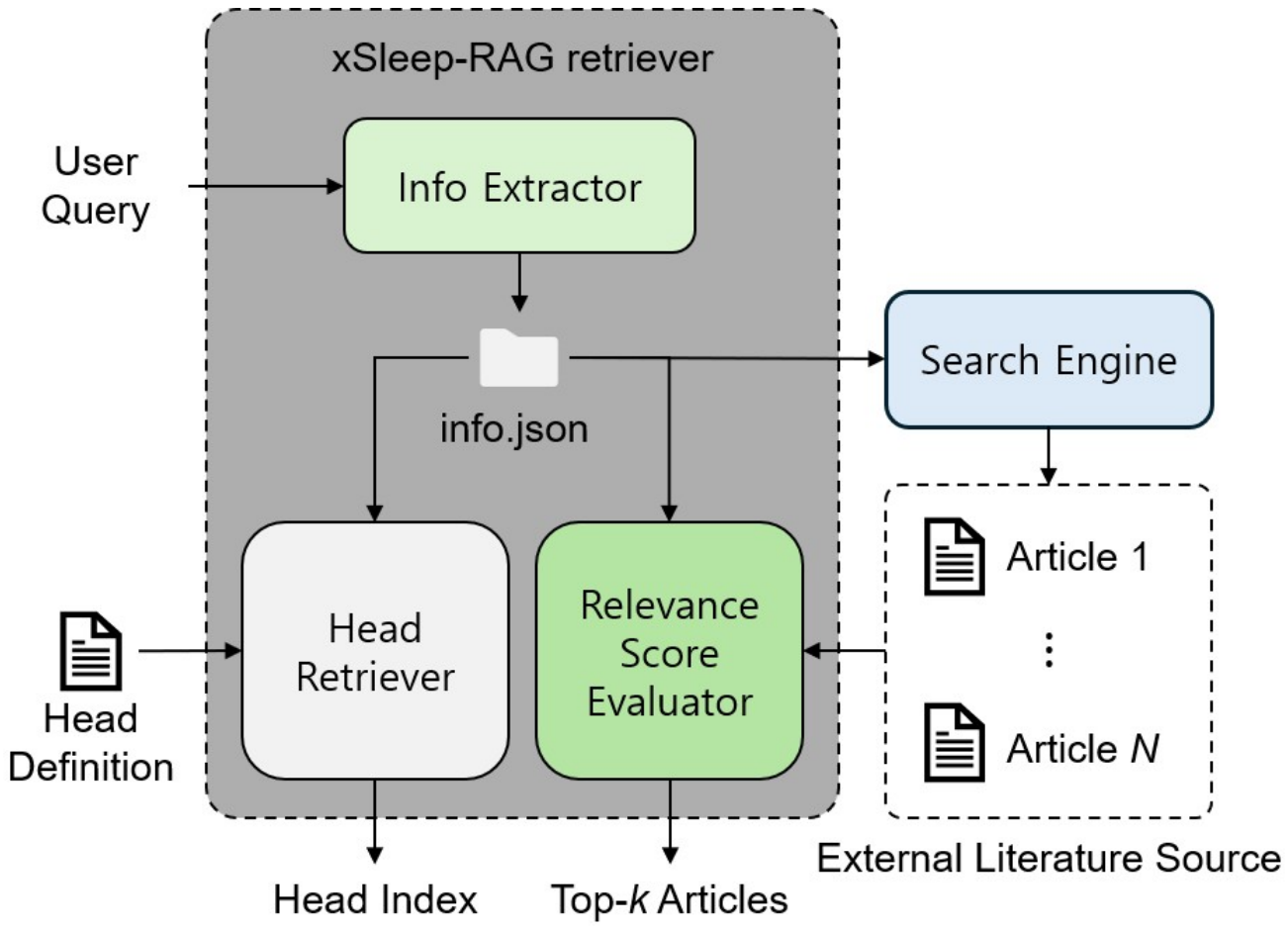

Fig. 2. Workflow of the xSleep-RAG retriever. PubMed [25] serves as the external literature source.

The Search Engine uses the extracted disease expression and sleep-related terms to query PubMed through the E-utilities API of the National Center for Biotechnology Information (NCBI) [25]. ESearch retrieves PubMed identifiers (PMIDs), and EFetch obtains the corresponding titles, abstracts, and bibliographic metadata. PubMed serves as the external literature source in Fig. 2.

The Relevance Score Evaluator scores each retrieved title–abstract pair against the disease-specific search intent derived from `info.json`. It ranks the articles by relevance and returns the top-$k$ articles, retaining their PMIDs and DOIs for citation. The selected articles and the prediction associated with the head index are then supplied to the LLM.

TABLE I
DATASET CONFIGURATION

| Outcome | Positive, $n$ | Negative, $n$ |
|---|---|---|
| Heart failure | 308 | 1,856 |
| Myocardial infarction | 321 | 1,843 |
| Stroke | 226 | 1,938 |
| Angina | 464 | 1,700 |
| All-cause mortality | 289 | 1,875 |

### *D. Evidence-Grounded Explanation*

The answer generator, Qwen3.8-9B-Distill, receives the original question, the selected outcome and its raw SleepFM score, both score percentiles, the participant's sleep summary, and the retrieved PubMed articles. The response interprets the score relative to the two reference groups and describes the participant's estimated sleep characteristics for the recorded night. The clinical explanation summarizes relevant findings from the retrieved abstracts, and the reference list identifies the cited studies by their PMIDs. The response ends with a binary six-year prediction (`Yes` or `No`). The structured record retains the original SleepFM score. If the retrieved abstracts provide no applicable evidence, the response can still report the model result and the sleep summary.

## IV. EXPERIMENTS AND RESULTS

### *A. Dataset*

We used data from the Sleep Heart Health Study (SHHS), a multicenter cohort study of sleep-disordered breathing and cardiovascular outcomes [27]. SHHS1 is the baseline visit, which collected overnight PSG recordings and demographic and clinical information from adults aged 40 years or older. SHHS provides annotations for sleep stages and respiratory events, as well as follow-up records for cardiovascular outcomes such as myocardial infarction and stroke. We used the baseline PSG, age, and sex as model inputs.

We selected four diseases covered by the SleepFM prediction head (heart failure, myocardial infarction, stroke, and angina) and included all-cause mortality. We screened 5,804 SHHS1 participants. We excluded 11 without a baseline PSG file and 21 with top-coded or out-of-range ages. Among the remaining participants, we excluded 3,608 whose records were insufficient to assess at least one of the four diseases or to establish survival status. We assessed disease and survival status using baseline and follow-up records through six years after the PSG or until death if it occurred sooner. The final cohort included 2,164 participants, of whom 967 were male and 1,197 were female. Table I shows the class counts for each outcome. We used age and sex at the baseline visit to generate five questions per participant, one for each disease and one for all-cause mortality, for a total of 10,820 user queries.

### *B. Experimental Setup*

The R5 and R10 evaluations use the 2,164 participants with one query per participant for each of the five outcomes. Only queries with correct disease extraction and medical entity linking are included in the downstream evaluation.

For each query, the Relevance Score Evaluator ranks the retrieved articles. R5 and R10 provide the five and ten highest-ranked articles to the answer generator, respectively. Qwen3.8-9B-Distill runs in bfloat16 precision with greedy decoding, thinking mode disabled, and a limit of 2,048 generated tokens per response.

Table IV compares R5 and R10 on the same 10,703 queries with correct disease extraction and medical entity linking. Both conditions use the same questions, selected SleepFM scores, and system prompt.

### *C. Evaluation Metrics*

We use the following automatic metrics to evaluate retrieval, clinical explanations, and final binary predictions. The downstream evaluation of retrieval, clinical explanations, and final binary predictions excludes queries with incorrect disease extraction or medical entity linking.

- **Citation Recall (CR).** The percentage of clinical explanation sentences fully supported by their cited PubMed abstracts. MiniCheck-Flan-T5-Large evaluates each sentence against its cited abstracts jointly [28], [29]. Sentences with missing or invalid citations, unavailable cited abstracts, or insufficient support score zero.
- **Citation Precision (CP).** The percentage of sentence–citation pairs in which the citation contributes evidence. Following ALCE, a citation counts if the cited set supports the sentence and either the citation supports it alone or removing the citation causes the set to lose support [29]. MiniCheck applies the same entailment threshold as for CR (support probability greater than 0.5).
- **Citation F1 (CF1).** CF1 is the harmonic mean of CR and CP [30]. It summarizes how well the citations support the explanation and how much each citation contributes.
- **Context Relevance@$k$ (CRel@$k$).** The percentage of the $k$ supplied articles per disease whose title and abstract substantively link a sleep characteristic, sleep disorder, or nocturnal physiology to that disease [31]. This measures whether the retrieved articles address the clinical topic before generation. Articles without abstracts score zero.
- **Answer Relevance (AR).** The percentage of generated clinical explanations that substantively address the relationship between sleep or nocturnal physiology and the requested disease [31]. The direct risk decision is excluded.
- **Disease Prediction Precision, Recall, and F1.** We compare the final `Yes`/`No` predictions with the SHHS outcome labels, treating `Yes` as the positive class. We count true positives (TP), true negatives (TN), false positives (FP), and false negatives (FN). Disease prediction precision (PR) is $\mathrm{TP}/(\mathrm{TP}+\mathrm{FP})$, recall (RE) is $\mathrm{TP}/(\mathrm{TP}+\mathrm{FN})$, and F1 is their harmonic mean.

TABLE II
PERFORMANCE OF XSLEEP-RAG ACROSS FIVE OUTCOMES USING THE FIVE HIGHEST-RANKED ARTICLES (R5).

| Outcome | CR | CP | CF1 | CRel@5 | AR | PR | RE | F1 |
|---|---|---|---|---|---|---|---|---|
| Heart failure | 88.65 | 59.71 | 71.35 | 100.00 | 98.98 | 18.25 | 88.93 | 30.28 |
| Myocardial infarction | 87.60 | 87.33 | 87.47 | 60.00 | 99.72 | 17.56 | 69.47 | 28.03 |
| Stroke | 87.46 | 49.01 | 62.82 | 100.00 | 99.26 | 12.64 | 80.53 | 21.85 |
| Angina | 80.76 | 73.95 | 77.21 | 60.00 | 99.27 | 25.43 | 79.11 | 38.49 |
| All-cause mortality | 53.49 | 49.26 | 51.29 | 80.00 | 99.86 | 16.70 | 81.66 | 27.73 |
| Overall | 79.40 | 60.92 | 68.94 | 80.00 | 99.42 | 18.02 | 79.73 | 29.39 |

All values are expressed as percentages. CR, CP, CF1, CRel@5, AR, PR, and RE denote citation recall, citation precision, citation F1, context relevance@5, answer relevance, disease prediction precision, and recall, respectively.

TABLE III
SLEEP STAGING PERFORMANCE OF PRETRAINED SLEEPFM.

| Metric | Value |
|---|---|
| ACC (%) | 85.40 |
| MF1 (%) | 78.75 |
| Cohen's kappa | 0.798 |
| Wake F1 (%) | 92.66 |
| N1 F1 (%) | 47.47 |
| N2 F1 (%) | 85.22 |
| N3 F1 (%) | 78.57 |
| REM F1 (%) | 89.80 |

ACC and MF1 denote accuracy and macro F1, respectively.

TABLE IV
COMPARISON OF CITATION QUALITY AND CONTEXT RELEVANCE BETWEEN R5 AND R10.

| Condition | CR | CP | CF1 | CRel@$k$ |
|---|---|---|---|---|
| R5 | 79.40 | 60.92 | 68.94 | 80.00 |
| R10 | 80.34 | 49.12 | 60.96 | 82.00 |

All values are percentages. CR, CP, CF1, and CRel@$k$ denote citation recall, citation precision, citation F1, and context relevance@$k$, respectively. Here, $k = 5$ for R5 and $k = 10$ for R10.

For the two relevance metrics, Qwen3.8-9B-Distill assigns binary judgments from the target disease and either the title–abstract pair or explanation. It selects the higher-scoring label token from 0 and 1. The evaluator receives no retrieval rank or condition name. Overall pools explanation sentences for CR, sentence–citation pairs for CP, article slots for CRel@5, and generated explanations for AR. CF1 uses the corresponding pooled CR and CP. Overall prediction precision, recall, and F1 use the pooled TP, FP, and FN counts across the five outcomes. Table II reports all metrics for R5.

## *D. Performance of Sleep Staging*

We compare predicted sleep stages with the SHHS reference annotations for wake, N1, N2, N3, and REM using matched 30-s epochs with valid annotations. ACC is the proportion of correctly classified epochs. Stage-specific F1 treats each stage as the positive class and the remaining stages as negative. MF1 is the unweighted mean of the five stage-specific F1 scores. Cohen's kappa measures agreement adjusted for chance.

Table III reports the five-stage sleep classification performance of pretrained SleepFM. Across 2,164 participants, epoch-level accuracy was 85.40%, macro F1 was 78.75%, and Cohen's kappa was 0.798. Stage-specific F1 ranged from 47.47% for N1 to 92.66% for wake, with N1 showing the lowest performance.

## *E. Performance of Info Extractor and Head Retriever*

The Info Extractor and Head Retriever correctly extracted the requested outcome and selected the corresponding SleepFM output for all 2,164 queries per outcome for heart failure, myocardial infarction, stroke, and all-cause mortality. For angina, disease extraction failed for 117 of 2,164 queries, yielding 94.59% accuracy for both extraction and medical entity linking, while all 2,047 correctly extracted queries were mapped to the correct head. We exclude any query with incorrect disease extraction or medical entity linking from the downstream evaluation, leaving 10,703 queries.

## *F. Performance of xSleep-RAG*

Using the top five articles (R5), xSleep-RAG achieved 79.40% CR, 60.92% CP, and 68.94% CF1 (Table II). For stroke, the cited abstracts jointly supported 87.46% of explanation sentences, while 49.01% of individual citations met the contribution criterion. All-cause mortality had the lowest CF1 (51.29%), with 53.49% CR and 49.26% CP. These results show that citation quality varied by outcome and that high sentence-level support could coexist with lower support from individual citations.

The evaluator judged 80.00% of the retrieved articles relevant (CRel@5) and 99.42% of the generated clinical explanations relevant (AR). The final binary predictions achieved 18.02% precision, 79.73% recall, and 29.39% F1 with `Yes` as the positive class. These prediction metrics use 10,696 valid decisions, with seven unparseable decisions excluded. The high AR and lower citation and prediction scores show that an on-topic explanation does not necessarily provide adequate citation support or an accurate outcome prediction.

Table IV compares citation quality and context relevance between R5 and R10 on the same 10,703 queries. CR increased from 79.40% in R5 to 80.34% in R10. CRel@5 for R5 and CRel@10 for R10 were 80.00% and 82.00%, respectively, indicating that the retriever supplied mostly relevant articles. CP decreased from 60.92% to 49.12%, and CF1 decreased from 68.94% to 60.96%. The answer generator may have added citations that were relevant to the topic but did not support the claims in its explanation.

The relatively low precision and F1 score of the final binary predictions may partly reflect the difficulty of interpreting relative hazard scores without task-specific training. We used the SleepFM scores only to compare each participant's relative risk with that of the reference groups. The LLM received neither examples linking hazard scores to observed disease outcomes nor a predefined decision threshold. It therefore had to infer the binary outcome from the relative risk information, estimated sleep characteristics, and retrieved literature. This may have contributed to the tendency to predict positive outcomes, resulting in high recall but low precision and F1 score.

### *G. Limitations and Future Work*

We used a fixed question template for each of the five diseases. Future studies should test how disease extraction and medical entity linking perform across different phrasings, including questions that use disease synonyms or abbreviations.

We used automated checks to assess whether the cited abstracts support the generated statements. Future studies should ask clinicians to assess whether the explanations are useful in practice and communicate the uncertainty of the evidence clearly. Identifying which features of an individual's recording contributed to the SleepFM prediction would require a separate feature attribution analysis.

Although xSleep-RAG currently provides text-based explanations, spoken explanations may improve information recall among individuals with low health literacy [32]. Speech rate can affect the comprehension of health information [33], while vocal intonation can influence how listeners interpret risk and uncertainty [34]. Future work could extend xSleep-RAG to provide spoken explanations of disease predictions through text-to-speech synthesis [35]–[37] and neural vocoding [38], [39]. Voice conversion techniques could further enable controlled variation in pitch, rhythm, and voice quality to investigate how these characteristics affect patients' understanding of predicted risks and their associated uncertainty [40]–[43].

## V. CONCLUSION

We propose xSleep-RAG, a framework that connects disease predictions from the pretrained SleepFM model with external clinical literature. Given a natural-language question, xSleep-RAG identifies the target disease, selects the corresponding SleepFM score, and retrieves relevant studies to generate an explanation with citations. Using the five highest-ranked articles, xSleep-RAG achieved 79.40% citation recall and 60.92% citation precision for its clinical explanations. By placing these scores in the context of published clinical evidence, xSleep-RAG helps bridge the gap between predicting disease risk from sleep recordings and communicating those predictions.